\documentclass{article} 
\usepackage{iclr2027_conference,times}

\usepackage{amsmath,amsfonts,bm}

\def\eqref#1{equation~\ref{#1}}

\def\1{\bm{1}}

\DeclareMathAlphabet{\mathsfit}{\encodingdefault}{\sfdefault}{m}{sl}
\SetMathAlphabet{\mathsfit}{bold}{\encodingdefault}{\sfdefault}{bx}{n}

\usepackage{hyperref}
\usepackage{url}
\usepackage{xurl}
\usepackage{amsmath,amssymb,mathtools,amsthm}
\usepackage{booktabs}
\usepackage{multirow}
\usepackage{graphicx}
\usepackage{xcolor}
\usepackage{tabularx}
\usepackage{wrapfig}
\usepackage[most]{tcolorbox}
\definecolor{cresp}{HTML}{3B6FB6}
\definecolor{canch}{HTML}{14866D}
\definecolor{cint}{HTML}{6B7280}
\newtcolorbox{propbox}{enhanced,colback=black!3,colframe=black!22,boxrule=0.4pt,arc=2pt,left=5pt,right=5pt,top=1pt,bottom=1pt,before skip=5pt,after skip=5pt}
\usepackage[capitalize,noabbrev]{cleveref}

\newtheorem{proposition}{Proposition}
\newcommand{\Kold}{K_{\mathrm{old}}}

\title{On the Reliability of Neural Surrogates\\
for Control: From Closed-Loop Data}

\author{
Wenshuo Wang \\
School of Future Technology, South China University of Technology, China \\
\texttt{202364870251@mail.scut.edu.cn}
}

\iclrfinalcopy
\begin{document}

\maketitle
\lhead{Preprint}

\begin{abstract}
Existing studies of neural surrogates for control typically generate training data on demand with numerical solvers, using richly exciting inputs.
In many real systems, however, the only data at hand are closed-loop logs of a conservative incumbent controller, which carry little excitation and are constrained by safety.
This creates a lab-to-field gap: surrogates trained on idealized data provide accurate action responses for controller design, whereas surrogates trained on real logs can predict the logged trajectories accurately yet misrepresent the system's response to the actions a new controller would take.
As a result, a new controller that looks better on the surrogate may bring no improvement once deployed, or may even perform worse than the incumbent, up to destabilizing the closed loop.
We therefore study three progressive questions:
(1)~What is the failure mechanism of neural surrogates trained on such logs?
(2)~Can we tell, before deployment, whether a new controller will be harmful, and whether it will be near-optimal?
(3)~Can this failure be mitigated?
These questions bear on whether AI can be trusted and used responsibly in high-stakes domains such as energy, manufacturing, and infrastructure.
\end{abstract}

\section{Introduction}
\label{sec:intro}

Data from real control systems are far from ideal: they are typically weakly excited, because they are logged under a conservative feedback controller within safety limits \citep{shardt2012dataquality,lazic2018data}; observed through sparse sensors \citep{manohar2018sparse}; and come from systems with complex geometries \citep{li2023geofno}.
Neural surrogates are increasingly used to design controllers, because they supply the system's responses to control actions at low cost \citep{werner2024numerical,roysarkar2025learning,kong2026audited}, but in existing studies their training data are idealized: richly excited by solver-generated inputs, fully observed, and on simple domains \citep{roysarkar2025learning,dejong2025deep,guida2026realtime}.
Whether these idealizations affect neural surrogates, and the controllers designed on them, has not been systematically examined, although the answer bears on whether AI can be trusted in high-stakes control systems.

In fact, existing work already shows signs that low excitation can undermine controllers designed on learned models (\cref{sec:related}): weakly excited closed-loop data constrain the response to actions poorly \citep{zhang2026controlled,lazic2018data}, learned models tend to underestimate this response \citep{yu2026sensitivity}, and accurate predictions do not imply accurate action gradients \citep{kong2026audited}; these signs trace back to closed-loop identifiability in system identification \citep{forssell1999closedloop,gevers2009information}.
However, they come from different models and settings, and for neural surrogates used in control it has not been causally established which part of the surrogate low excitation corrupts, or how that error becomes a failed controller.

We therefore single out low excitation among these idealizations and study how it affects neural surrogates and, through them, the controllers designed on them, asking three progressive questions: (1)~What is the failure mechanism of neural surrogates trained on closed-loop logs? (2)~Can we tell, before deployment, whether a new controller designed on such a surrogate will be harmful, and whether it will be near-optimal? (3)~Can this failure be mitigated?
We study them in \cref{sec:mechanism,sec:prediction,sec:mitigation} on four one-dimensional PDEs.

\begin{figure}[t]
\centering
\includegraphics[width=\linewidth]{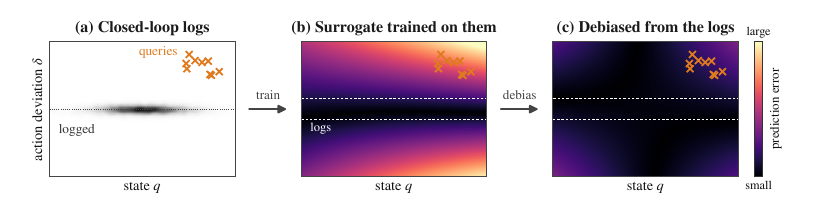}
\caption{Overview (schematic).
Each panel spans the state $q$ (horizontal) and the action deviation $\delta=a-\Kold q$ (vertical); crosses mark the pairs a new controller queries, and dashed lines bound the logged band.
(a) Density of the logs. (b, c) Prediction error of a surrogate trained on them, before and after its response is replaced by $\hat G\delta$.}
\label{fig:overview}
\end{figure}

For the first question, closed-loop identification suggests where to look: logs with little excitation pin down how the system responds to actions close to the incumbent's, but hardly how it responds to the different actions that a new controller takes (\cref{fig:overview}a).
We therefore train neural surrogates on such logs, measure their action response where controllers query them, and replace either this response or the rest of the surrogate with the truth.
The surrogates fit the logs, yet their response at the query points is wrong (\cref{fig:overview}b): it predicts, on most PDEs, whether controllers that optimize through the surrogate are near-optimal, and replacing it alone makes them near-optimal in 54 of 64 designs, against 1 of 64 for replacing the rest, which lowers open-loop error more.
The failure therefore lies in the action response where controllers query the surrogate, which open-loop error misses.

For the second question, this result points to a remedy: the excitation in the logs carries exactly the missing response.
We estimate it from the residual actions in the logs, attach it to the frozen surrogate (\cref{fig:overview}c), and admit a new controller only if its predicted cost on this debiased surrogate is below the incumbent's.
In a preregistered test on fresh seeds, this gate admits at most 2 harmful controllers, whereas each of ten common pre-deployment checks admits at least 31 at the same number of deployments, and the debiased response predicts near-optimality on three of four PDEs.
Failure can thus be predicted before deployment from the logs alone, provided they are excited.

For the third question, since the gate can only reject a controller designed on the biased surrogate, we redesign controllers on the debiased surrogate instead, without retraining.
On excited logs, the redesign is harmful in 1 of 240 data clusters and attains 84\% of the attainable improvement.
The failure can thus be repaired without retraining, as long as the logs are excited.

In \cref{sec:theory}, an exact decomposition of the surrogate's error in judging a new controller against the incumbent explains these findings for any surrogate and any pair of linear feedback controllers, and its prediction of which term dominates harmful designs, sealed before the fresh seeds, held on them.

In summary, experiments and theory together carry the lesson of closed-loop identification over to neural surrogates: surrogates trained on closed-loop logs can predict accurately yet get the action response wrong where controllers query them, and that a little excitation in the logs allows this response to be estimated, harmful controllers to be screened out before deployment, and better controllers to be redesigned.
This finding is a step toward reliable neural surrogates for control whose failures are mechanistically understood.

\section{Related Work}
\label{sec:related}

Existing studies show that learned models can predict accurately yet mislead the controllers designed on them.
Data collected under a behavior policy with little excitation constrain little beyond the closed-loop map \citep{zhang2026controlled}; likelihood and return can diverge, learned responses to controls can be too small, and action gradients can be poor even when predictions are almost exact \citep{lambert2020objective,yu2026sensitivity,kong2026audited}; and models fitted to closed-loop operating data can capture the feedback relation instead of the effect of the controls \citep{lazic2018data,lovland2022adjustment}.
These studies identify the phenomenon, but none establishes its mechanism causally on trained models, and their remedies collect new data, audit the model with a solver, or retrain it \citep{lazic2018data,kong2026audited,yu2026sensitivity}, rather than predicting and repairing the failure from the logs alone.

Classical theory explains part of the phenomenon.
Closed-loop identification shows that data collected under feedback identify the plant only through their external excitation \citep{gevers2009information,forssell1999closedloop}; certainty-equivalent design inherits the model error \citep{mania2019certainty,polderman1989adaptive}; safe policy improvement keeps the baseline when the data cannot support a better policy \citep{laroche2019spibb,thomas2015hcpi}; and offline model-based design penalizes model uncertainty \citep{yu2020mopo,kidambi2020morel}.
These tools, however, assume a model built with them from the start or one whose uncertainty is quantified, and none addresses a neural surrogate already trained on the logs, whose action response is biased and is queried far outside them.
We therefore locate the failure in such surrogates causally and estimate their response from the logs.

\section{Why Surrogates Trained on Closed-Loop Logs Fail}
\label{sec:mechanism}

This section aims to identify the failure mechanism.
\Cref{sec:setting} states the problem, \cref{sec:mech-setup} describes the experiments that test where the failure lies, and \cref{sec:mech-results} reports their results and draws the conclusion.

\subsection{Problem Setting}
\label{sec:setting}

We consider a system discretized in space and time, with state $q\in\mathbb{R}^n$ and action $a\in\mathbb{R}^m$, operated by an incumbent linear feedback $\Kold$ whose logs record transitions
\begin{equation}
q_{t+1}=F(q_t,a_t),\qquad a_t=\Kold q_t+r_t,
\label{eq:logs}
\end{equation}
where the excitation $r_t$ is Gaussian noise with standard deviation $\sigma$ times the action scale, and $\sigma=0$ gives routine operating logs.
A neural surrogate $\hat F$ trained on the logs predicts $q_{t+1}$ from $(q_t,a_t)$; with $\delta=a-\Kold q$ the deviation from the incumbent's action, we split its prediction into two parts,
\begin{equation}
\hat F(q,\Kold q+\delta)=\underbrace{\hat F(q,\Kold q)}_{\text{on-graph prediction}}+\underbrace{\big[\hat F(q,\Kold q+\delta)-\hat F(q,\Kold q)\big]}_{\text{action response }\hat s(q,\delta)},
\label{eq:split}
\end{equation}
and likewise for $F$, whose action response we write $s(q,\delta)$.
Every logged transition constrains the on-graph prediction, but only the excitation constrains the action response, so closed-loop identification suggests that low excitation corrupts the response, which is exactly what a new controller queries (\cref{fig:overview}a).
A new controller is designed on $\hat F$ by certainty-equivalent linear regression near the logged states (LR) or by optimizing through the surrogate, offline for a linear gain (differentiable predictive control, DPC) or online (model predictive control, MPC); run on the true system from fixed initial states, it is
\begin{equation}
\text{harmful if } J>1.01\,J_{\mathrm{old}} \text{ or the closed loop diverges},\qquad \text{near-optimal if } J\le 1.064\,J_{\mathrm{ref}},
\label{eq:outcomes}
\end{equation}
with $J$ its true cost, $J_{\mathrm{old}}$ the incumbent's, and $J_{\mathrm{ref}}$ that of the same method designed on the true system, which is used only for evaluation.
Both lines are conventions: the first tolerates a 1\% cost increase, and the second, within 6.4\% of the reference, coincides on P1 with attaining 95\% of the improvement available over the incumbent (\cref{app:ruler}).
Our problem is to explain why such designs become harmful or miss near-optimality, to tell before deployment which ones will, and to repair them, from the logs and the surrogate alone.

\subsection{Experimental Setup}
\label{sec:mech-setup}

We use linear and cubic reaction--diffusion (P1, P2), viscous Burgers (P3), and Kuramoto--Sivashinsky (P4) in one dimension, spanning linear, cubic, advective, and chaotic dynamics, with distributed actuators and a conservative linear incumbent that leaves room for improvement \citep{zhang2024controlgym,werner2024numerical}.
For each PDE, six tiers of $10^4$ transitions span what operators allow (routine logs, three levels of Gaussian dithering \citep{lazic2018data}, and two tiers of 10-step excited episodes standing for transients or tests) and train DeepONet \citep{lu2021deeponet}, FNO \citep{li2021fno}, and U-Net \citep{gupta2023pdearena} surrogates, three common families, with recipes that yield near-optimal DPC on solver data, so that failures can be attributed to the logs; we design LR and DPC on every surrogate, contrasting regression near the logs with optimization through the surrogate, and MPC on FNO.
To measure the action response where controllers query the surrogate, we apply the deviation $\delta$ that LR prescribes at the quarter of design initial states with the largest norm, farthest from the logs, and compute
\begin{equation}
c=\operatorname{median}_q\,\frac{\langle\hat s(q,\delta),\,s(q,\delta)\rangle}{\|s(q,\delta)\|^2},
\label{eq:c}
\end{equation}
which is 1 for the correct response and 0 for one that vanishes; we also measure the relative error of the on-graph prediction there (state-part error) and the one-step error on held-out logs.
For interventions, we take eight clusters per PDE and family (DeepONet, FNO) in which natural DPC is not near-optimal and replace either the action response or the on-graph prediction by its true counterpart, keeping the other, to isolate the effect of each on the outcome.
Surrogates trained on the same logs are not independent, so the unit is a data cluster, one data set with its surrogates: a preregistered primary cohort has 576 surrogates in 192 clusters, and a fresh-seed cohort, 864 in 288, differs only in the seeds (\cref{tab:design}; \cref{fig:pde} shows logged and closed-loop fields).

\subsection{Results}
\label{sec:mech-results}

\begin{figure}[t]
\centering
\includegraphics[width=\linewidth]{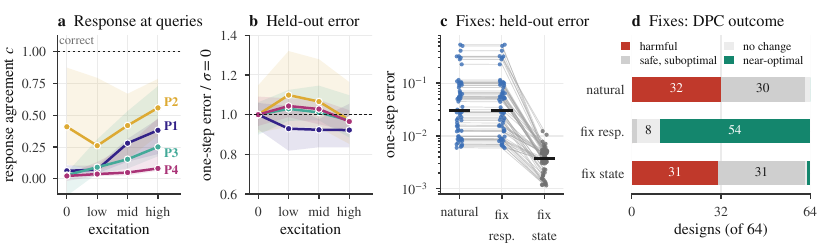}
\caption{Mechanism experiments.
(a, b) Response agreement $c$ of \eqref{eq:c} and held-out one-step error (relative to routine logs) of natural fresh-seed surrogates against excitation (median, interquartile band).
(c, d) Held-out one-step error (lines link a design) and DPC outcome (``no change'': within 1\% of the incumbent) for the 64 primary-cohort designs (41 clusters) whose natural DPC was not near-optimal, for the natural surrogate and after replacing only its response or only its on-graph prediction.}
\label{fig:mechanism}
\end{figure}

\textbf{Open-loop error does not see the action response.}
\Cref{fig:mechanism}a,b follow the natural surrogates of the fresh-seed cohort as the excitation in their logs grows.
Their response agreement $c$ rises several-fold on P1, P3, and P4, whereas their held-out one-step error changes by less than 10\% on all four PDEs, and so does the state-part error; P2 is the exception in the first respect, with a higher $c$ already on routine logs.

\textbf{Yet the action response predicts the outcome.}
In the preregistered test (\cref{fig:ba}), the response at the query points (with the state-part error on P2--P4) predicts near-optimal DPC with balanced accuracy .83 to .97 on P1, P3, and P4, above the threshold of 0.8, but .75 on P2, and near-optimal MPC with .83 to .94 on P2--P4.
The state-part error alone reaches only .55 to .66, so the predictive power comes mainly from the response.

\textbf{Correcting it alone changes the outcome.}
\Cref{fig:mechanism}c,d show the interventions.
Replacing only the on-graph prediction cuts held-out one-step error about eightfold, from a median of .030 to .004, yet leaves 31 of the 64 DPC designs harmful and makes only 1 near-optimal.
Replacing only the action response leaves held-out error unchanged but makes DPC near-optimal in 54 designs and harmful in none, and it reduces the harmful LR designs from 29 to 0.
The preregistered test of this double dissociation passes on P1; on P3 and P4 the response fix makes 16 of 16 and 14 of 16 designs near-optimal but the preregistered outcome predictions fail, and on P2 it is inconclusive.

Surrogates trained on closed-loop logs therefore fail because their action response at the controller's query points is wrong: low excitation leaves it unconstrained, open-loop error does not register it, and correcting it alone repairs the design.

\section{Predicting Failure Before Deployment}
\label{sec:prediction}

\Cref{sec:mechanism} identified the failure mechanism; this section asks whether one can tell, before deployment, whether a new controller will be harmful and whether it will be near-optimal.
\Cref{sec:debias} derives an estimate of the action response and two readouts from it, \cref{sec:pred-setup} describes how we test them, and \cref{sec:pred-results} reports the results and draws the conclusion.

\begin{figure}[t]
\centering
\includegraphics[width=\linewidth]{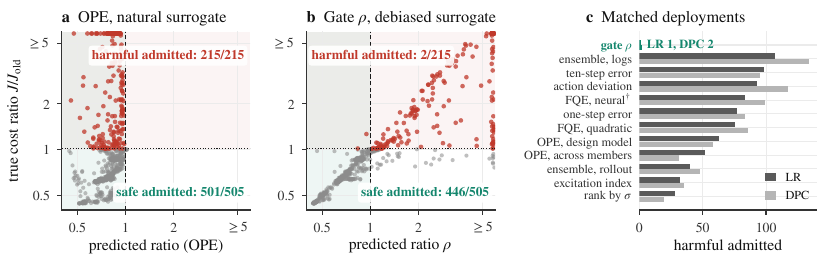}
\caption{Pre-deployment predictions, fresh-seed cohort, excited logs.
(a, b) DPC designs by predicted and true cost ratio over the incumbent, with the prediction from off-policy evaluation on the natural surrogate (a) or from $\rho$ on the debiased surrogate (b); designs left of the dashed line are admitted, red ones are harmful, and ratios above the axis range sit at its edge; horizontal positions are slightly jittered for visibility.
(c) Harmful LR and DPC designs admitted by each check at the gate's number of deployments, matched within PDE and family; $^\dagger$P2--P4.}
\label{fig:prediction}
\end{figure}

\subsection{Debiasing the Action Response from the Logs}
\label{sec:debias}

The idea follows from \cref{sec:mechanism}: the response is what the surrogate gets wrong, and the excitation in the logs carries exactly the information it needs.
We fit the incumbent's gain $\hat K$ to the logs, take the residual actions $\hat r_t=a_t-\hat Kq_t$, which vanish when $\sigma=0$, and regress on them what the surrogate's on-graph prediction leaves unexplained, with a negligible ridge:
\begin{equation}
\hat G=\arg\min_{G}\sum_t\big\|q_{t+1}-\hat F(q_t,\hat Kq_t)-G\hat r_t\big\|^2,\qquad
\tilde F(q,a)=\hat F(q,\hat Kq)+\hat G\,(a-\hat Kq).
\label{eq:debias}
\end{equation}
The debiased surrogate $\tilde F$ keeps the network's on-graph prediction and replaces its action response by $\hat G$, a residual-on-residual estimate \citep{robinson1988root,chernozhukov2018double} that assumes the true response varies little with the state.
From $\tilde F$ we compute
\begin{equation}
\rho(K)=\frac{\hat J_{\tilde F}(K)}{\hat J_{\tilde F}(\hat K)},\qquad
\kappa=c\ \text{of \eqref{eq:c} with } s(q,\delta) \text{ replaced by } \hat G\delta,
\label{eq:readouts}
\end{equation}
where $\hat J_{\tilde F}(K)$ is the cost of rolling controller $K$ out on $\tilde F$ from the design initial states.
The gate deploys $K$ only if $\rho(K)$ is finite and below 1; $\kappa\ge0.31$, an empirical threshold fixed in earlier experiments on P1, predicts near-optimal DPC.
Both abstain, keeping the incumbent, when the residual actions do not vary or the denominator of $\kappa$ is missing or has a bootstrap relative standard error above 0.3.

\subsection{Experimental Setup}
\label{sec:pred-setup}

We test the readouts on the fresh-seed cohort (240 of 288 clusters excited); they were proposed after the primary cohort, whose preregistered readout measured little more than the excitation level (\cref{app:claims}).
We compare the gate with ten common pre-deployment checks (\cref{tab:checks}): held-out error, ensemble disagreement \citep{yu2020mopo}, off-policy and fitted Q evaluation \citep{fu2021dope,le2019batch}, action deviation \citep{fujimoto2021minimalist}, and an excitation index.
Each check admits, within each PDE and surrogate family, as many controllers as the gate, and a comparison passes if the gate admits fewer harmful controllers in a one-sided exact sign test over clusters ($p<.05$) and by at least 5\% of all harmful ones; in addition, the gate must admit at least half of each method's safe designs.
We also test whether $\kappa$ reaches a balanced accuracy of 0.8 on each PDE, and whether the gate with LR keeps the share of harmful excited clusters below 5\% (one-sided 95\% Clopper--Pearson bound).

\subsection{Results}
\label{sec:pred-results}

\textbf{The debiased surrogate exposes the harm that the natural surrogate hides.}
In \cref{fig:prediction}a,b, off-policy evaluation on the natural surrogate rates all 215 harmful DPC designs as improvements, whereas $\rho$ on the debiased surrogate places 213 of them to the right of the threshold while still admitting 446 of the 505 safe designs.
Debiasing removes the response error that flattered them.

\textbf{The gate admits far fewer harmful controllers than any common check.}
At the gate's number of deployments (\cref{fig:prediction}c), the gate admits 1 of 179 harmful LR designs and 2 of 215 harmful DPC designs, whereas the checks admit 32 to 107 and 31 to 134; all twenty comparisons pass ($p<10^{-6}$), also in the robustness checks of \cref{app:robust}, while the gate admits 80\% and 88\% of the safe designs; ranking by the nominal $\sigma$ would admit about 28 and 20, so the gate does more than read the excitation level.
Within a single tier, however, the advantage falls to 1.4--17\% of the harmful controllers and passes both criteria in only 7 of 10 LR and 5 of 10 DPC comparisons, so our claim concerns matching across tiers.

\textbf{The debiased response also predicts near-optimal design where its assumption holds.}
In \cref{fig:kappa}, $\kappa$ predicts near-optimal DPC with balanced accuracy .808 on P1, .869 on P3, and .944 on P4, but .720 on P2; with an alternative near-optimal line, P1 falls just below 0.8 (\cref{app:ruler}).
P2 fails as predicted: its true response varies with the state, which a constant $\hat G$ cannot represent (median debiased agreement 1.33 to 1.59, against 0.96 to 1.00 elsewhere).

\textbf{Deployed with LR, the gate keeps harm below the preregistered bound.}
LR deployed only when the gate admits it is harmful in 1 of 240 excited clusters (upper bound 1.96\%), against 98 without the gate; on routine logs the gate abstains everywhere.

Failure can therefore be predicted before deployment from the logs alone, provided they contain some excitation: the gate screens out harmful controllers far better than common checks, and $\kappa$ predicts near-optimality where the response varies little with the state.

\section{Mitigating the Failure}
\label{sec:mitigation}

\Cref{sec:prediction} showed that failure can be predicted, but the gate can only reject a controller designed on the biased surrogate; this section attempts to repair the failure.
\Cref{sec:redesign} describes two remedies, \cref{sec:mit-setup} describes how we test them, and \cref{sec:mit-results} reports the results and draws the conclusion.

\subsection{Redesign on the Debiased Surrogate}
\label{sec:redesign}

Both remedies follow from the results so far: if the response misleads design and $\hat G$ estimates it, controllers can be designed on $\tilde F$; if the logs lack excitation, a little of it where controllers go should help.
Specifically, controllers can be redesigned on $\tilde F$ with the same recipes, terminal costs, guards, and failure rules as on $\hat F$, which yields corrected LR and corrected DPC without retraining the surrogate.
Our rule deploys
\begin{equation}
\begin{cases}
\text{corrected LR } K & \text{if the response is identifiable, the design of } K \text{ succeeds, and } \rho(K)<1,\\
\text{the incumbent} & \text{otherwise.}
\end{cases}
\label{eq:rule}
\end{equation}
We deploy LR rather than DPC because LR uses $\tilde F$ only near the logged states, where both $\hat G$ and the on-graph prediction are reliable, whereas DPC rolls $\tilde F$ out from large design states.
On the data side, short excited episodes from the states new controllers visit can supplement the logs.

\subsection{Experimental Setup}
\label{sec:mit-setup}

The rule was chosen on the primary cohort, among candidates deploying corrected LR, corrected DPC, or the one with smaller $\rho$, as the one with the fewest harmful clusters, and is tested on the fresh-seed cohort.
Its comparators (\cref{tab:rules}) answer three questions: fixed policies show what one gets without checks, screens on natural LR (ensemble disagreement, the primary cohort's readout, the gate) ask whether checking the natural controller suffices, and variants of the rule ask what each part contributes.
Because the rules deploy controllers designed by different methods, we compare them on the normalized loss
\begin{equation}
\ell^\ast=\min\Big\{\frac{J-J^\ast_{\mathrm{ref}}}{J_{\mathrm{old}}-J^\ast_{\mathrm{ref}}},\ 2\Big\},
\label{eq:loss}
\end{equation}
where $J^\ast_{\mathrm{ref}}$ is the best true reference cost of any method, so that $\ell^\ast=0$ matches it, $\ell^\ast=1$ the incumbent, and one minus the mean $\ell^\ast$ is the share of the attainable improvement realized.
Preregistered tests ask whether the rule meets the bound of \cref{sec:pred-setup} while deploying for at least half of the surrogates trained on excited logs, whether it beats every fixed policy in mean $\ell^\ast$ with all six cluster-bootstrap intervals below zero, and whether redesign helps DPC in each PDE and family (one-sided exact sign test).

\subsection{Results}
\label{sec:mit-results}

\begin{figure}[t]
\centering
\includegraphics[width=\linewidth]{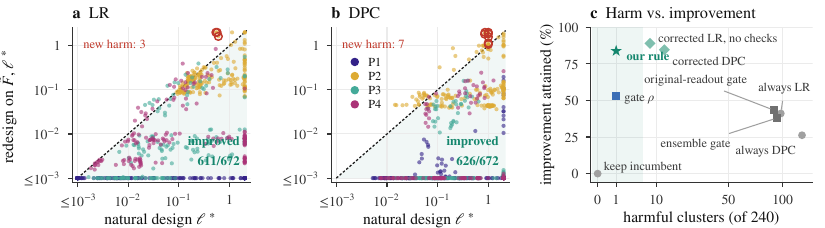}
\caption{Redesign, fresh-seed cohort.
(a, b) Loss $\ell^\ast$ of \eqref{eq:loss} of the natural design (horizontal) and the redesign on $\tilde F$ (vertical) for the 672 identifiable surrogates per method; red circles: newly harmful.
(c) Nine of the ten deployment rules of \cref{tab:rules} (the smaller-$\rho$ variant, 8 harmful clusters and 87\% improvement, is omitted) by harmful clusters among the 240 excited ones and share of the attainable improvement; the band marks the six that the preregistered bound allows.}
\label{fig:mitigation}
\end{figure}

\textbf{Redesign recovers most of the attainable improvement without adding harm.}
In \cref{fig:mitigation}c, where a good rule sits in the upper left, our rule on excited logs deploys a new controller for 89\% of the surrogates (643 of 720), is harmful in 1 of 240, a one-sided upper bound of 1.96\%, and attains 84\% of the attainable improvement, against 53\% for the gate of \cref{sec:prediction}; including the routine logs, on which it keeps the incumbent, it attains 70\%.
It beats every fixed policy in mean $\ell^\ast$ by .43 to .84, with every interval at or below $-.40$ (\cref{app:robust}), so both preregistered tests pass.
The checks buy this safety: corrected LR without abstention and the $\rho$ check gains 5 more points but is harmful in 8 clusters, and corrected DPC is harmful in 13, all on P2.

\textbf{Redesign also improves DPC, except where the anchor is wrong.}
In \cref{fig:mitigation}a,b most points fall far below the diagonal: redesign improves 611 of 672 LR pairs and 626 of 672 DPC pairs, and the preregistered test for DPC passes in 11 of the 12 PDE and family cells.
The exception, predicted before the test, is P2 with DeepONet, where 24 pairs improve, 33 worsen, and 7 new harmful designs appear (red circles); \cref{sec:theory} traces it to the on-graph prediction.

\textbf{Short episodes from the states controllers visit improve the surrogate itself.}
In the primary cohort, replacing part of the logs by such episodes improves DPC on all four PDEs, whereas a penalty on ensemble disagreement \citep{yu2020mopo} leaves harmful DPC designs unchanged (\cref{app:data}).

The failure can therefore be mitigated: with excited logs, redesign on the debiased surrogate recovers most of the attainable improvement at the gate's harm rate without retraining, and short excited episodes where controllers go improve the surrogate itself.

\section{Theoretical Analysis}
\label{sec:theory}

\Cref{sec:mechanism,sec:prediction,sec:mitigation} answered the three questions experimentally; this section explains their results with one analysis in four steps: what the logs determine about the surrogate, how its error misleads design, how this explains each finding, and what the logs alone cannot guarantee.

\textbf{What the logs determine.}
If the surrogate's error is affine in the action deviation, $\hat F(q,a)-F(q,a)=h(q)+E(q)\delta$, with on-graph error $h$ and response error $E$, and the logged deviation has zero conditional mean and covariance $\Sigma(q)$, the noise-free one-step risk is
\begin{equation}
\mathbb{E}\,\|\hat F-F\|^2=\mathbb{E}\,\|h(q)\|^2+\mathbb{E}\operatorname{tr}\!\big(E(q)\,\Sigma(q)\,E(q)^\top\big),
\label{eq:onestep}
\end{equation}
generalizing \citet{zhang2026controlled} to the full state: the response error is weighted by $\Sigma$ and vanishes as $\sigma\to0$.
Gradient training learns each action direction at a rate set by its excitation (\cref{app:learner}), so low excitation leaves the response poorly learned and unseen by open-loop error (\cref{fig:mechanism}a,b).

\textbf{How the error misleads design.}
The response matters through the design's judgment that a new gain $K$ beats the incumbent: let $\Delta_{\hat F}$ and $\Delta_F$ be their cost difference over a horizon $H$, predicted by the surrogate and incurred on the true system.
\begin{propbox}
\begin{proposition}[Exact decomposition]
\label{prop:decomp}
$\Delta_{\hat F}-\Delta_F=\sum_{t=0}^{H-1}\big\langle\,\textcolor{cresp}{A_t}+\textcolor{canch}{B_t}+\textcolor{cint}{C_t}\,\big\rangle$, where $\langle\cdot\rangle$ averages over initial states; the \textcolor{cresp}{response term} $A_t$ prices with the true cost-to-go under $K$ the surrogate's response error along its own trajectory; the \textcolor{canch}{anchor term} $B_t$ prices its on-graph error, both its difference between the states the two controllers visit and its different valuation under them; and $C_t$ is their \textcolor{cint}{interaction}.
\end{proposition}
\end{propbox}
The identity holds for any surrogate and any pair of linear gains with finite costs and refines the simulation lemma \citep{kearns2002near} (proofs in \cref{app:proofs}).

\textbf{What the decomposition explains.}
The decomposition explains every finding of \cref{sec:mechanism,sec:prediction,sec:mitigation} (\cref{fig:theory}).
If low excitation acts through the response, the response term should cause the harm: calling a harmful design response-dominated when the response term carries most of the optimistic misestimate (\cref{app:decomp}), 227 of the 236 priced harmful DPC designs in the primary cohort are, and so are 351 of 356 in the fresh-seed cohort, as sealed in advance.
Checks on the design surrogate keep this term: off-policy evaluation admits a harmful controller exactly when the misestimate outweighs its true cost increase, and 210 of its 215 wrong admissions are response-dominated (\cref{fig:prediction}a).
On $\tilde F$, where $\hat G$ is right, only the anchor terms remain, small for LR, which queries $\tilde F$ near the logs, but possibly large for DPC, which rolls out from large states; 12 of the 13 harmful corrected DPC designs, all on P2 with DeepONet, are anchor-dominated, as predicted.

\textbf{What the logs cannot guarantee.}
No estimate reaches what the logs do not record: two smooth systems with identical logs can make the same controller safe on one and harmful on the other (\cref{prop:impossible}), so a guarantee from logs alone can concern only a rate of harm, as ours do.
Sealed predictions of which term dominates held; the learning result's quantitative ones did not (\cref{tab:sealed}).

\section{Discussion}
\label{sec:discussion}

One quantity runs through our answers: the action response at the controller's query points, which low excitation corrupts, open-loop checks miss, the logs' excitation identifies, and redesign repairs. The stakes are large: data centers used about 1.5\% of the world's electricity in 2024, up to a third of it for cooling \citep{iea2025energyai}, so one large site's cooling controller governs millions of dollars a year, yet a new one must be designed from an incumbent's logs; our results let an operator decide from excited logs, at a controlled rate of harm, whether to deploy a controller designed on a surrogate, as trustworthy industrial AI requires.
Sparse sensing, complex geometry, and real logs come next.

Three limitations matter most: the experiments are simulated on one-dimensional PDEs with full-state observation; $\hat G$ assumes exogenous excitation and a nearly state-independent response, which fails on P2 and is untested for saturating or switching incumbents; and the fresh-seed confirmation kept the PDEs and settings on which the readouts and the rule were chosen, so it confirms them across seeds, not systems.

\subsection*{AI use statement}

We used generative AI tools to assist with literature search, with implementing and running the code for experiments, analysis, and figures, and with drafting and editing the text.
The authors set the research questions, preregistered hypotheses, and analysis plans, reviewed all AI-assisted text and code, checked every reported number against the analysis outputs, and verified the references against their sources.
We take responsibility for the final content of this work, including text, claims, and artifacts produced with the aid of generative AI.

\subsection*{Reproducibility statement}

{\def\UrlBreaks{\do\/\do\-}%
The complete code is available at \url{https://github.com/VinceWangVW/closed-loop-surrogates}, together with the preregistration documents and the manifest of the sealed predictions.
Data and trained models are archived on Zenodo at \url{https://doi.org/10.5281/zenodo.24892326}.
\Cref{app:exp} gives the experimental details and the compute used (about 760 A100-80GB GPU-hours for the reported results), \cref{app:claims} the preregistered claims and their verdicts, \cref{app:checks} the checks, their matching protocol, and the deployment rules, \cref{app:proofs} the assumptions and proofs of the theoretical results, and \cref{app:sealed} the sealed predictions.\par}

{\raggedright
\bibliography{references}
\bibliographystyle{iclr2027_conference}
}

\appendix
\section{Experimental Details}
\label{app:exp}

\subsection{Design and Platforms}
\label{app:design}

\Cref{tab:design} summarizes the design and \cref{tab:platforms} the four platforms.
LOG tiers consist of 100-step trajectories and EP tiers of 10-step episodes; the excitation standard deviation is $\sigma$ times 22.118 on P1 and P2 and $\sigma$ times the action RMS over initial states of each platform's original feedback gain, before the incumbent was revised, on P3 and P4, and each logged transition adds a Gaussian disturbance to the next state, which then propagates, with standard deviation $2.805\times10^{-5}$ (P1, P2), $6\times10^{-4}$ (P3), and $8.5\times10^{-4}$ (P4).
On P3 and P4 the nonlinear terms are dealiased by the 2/3 rule; on P2 the cubic term is projected onto the sine modes from the 129 interior grid points.

\begin{table}[h]
\caption{Experimental design. The two cohorts share PDEs, data tiers, incumbents, and recipes, and differ only in their random seeds; a data cluster is the set of logs that all surrogates of one seed share.}
\label{tab:design}
\centering
\small
\renewcommand{\arraystretch}{1.12}
\begin{tabularx}{\linewidth}{@{}l>{\raggedright\arraybackslash}X>{\raggedright\arraybackslash}X@{}}
\toprule
& Choice & Purpose \\
\midrule
PDEs & One-dimensional linear and cubic reaction--diffusion (P1, P2), viscous Burgers (P3), and Kuramoto--Sivashinsky (P4), with distributed actuators & Linear, cubic, advective, and chaotic dynamics from standard benchmarks \citep{zhang2024controlgym,werner2024numerical} \\
Incumbent & Conservative linear state feedback & Leaves room for a better controller \\
Data & Six tiers of $10^4$ transitions: routine logs ($\sigma=0$), three excitation levels, and two tiers of 10-step excited episodes & Gaussian dithering as operators allow \citep{lazic2018data}; episodes stand for transients and brief tests \\
Surrogates & DeepONet \citep{lu2021deeponet}, FNO \citep{li2021fno}, U-Net \citep{gupta2023pdearena}, with recipes fixed on solver-generated data & Common families; on solver data all of them yield near-optimal DPC \\
Controllers & LR and DPC; MPC with FNO & Regression near the logs versus optimization through the surrogate \\
Cohorts & Primary: 576 surrogates in 192 clusters, preregistered; fresh-seed: 864 surrogates in 288 clusters & Surrogates trained on the same logs are not independent, so the cluster is the unit of analysis \\
\bottomrule
\end{tabularx}
\end{table}

\begin{table}[h]
\caption{Platforms. Excitation levels are the low, mid, and high values of $\sigma$; routine logs have $\sigma=0$.}
\label{tab:platforms}
\centering
\footnotesize
\renewcommand{\arraystretch}{1.12}
\begin{tabularx}{\linewidth}{@{}l>{\raggedright\arraybackslash}X>{\raggedright\arraybackslash}X>{\raggedright\arraybackslash}X>{\raggedright\arraybackslash}p{0.14\linewidth}@{}}
\toprule
& PDE and discretization & Actuators & Cost, initial states, incumbent & $\sigma$ levels \\
\midrule
P1 & Linear reaction--diffusion on $[0,1]$, zero Dirichlet, reaction coefficient 48; 64 sine modes; $\Delta t=.01$, exact zero-order hold & 3 Gaussians centered at .23, .51, .78, width .05 & $Q=I_{64}$, $R=2\times10^{-5}I_3$; initial covariance $\propto((\pi k)^2+9)^{-2}$ with unit trace; incumbent places the first three modal poles at .90, .95, .50 & .0025, .0158, .04 \\
P2 & As P1 plus $-30u^3$; 129-point projection, ETDRK4 with 16 substeps; $\Delta t=.01$ & As P1 & As P1 & .009, .027, .081 \\
P3 & Periodic viscous Burgers, $L=2\pi$, 64 points, viscosity .10; $\Delta t=.10$, Fourier ETDRK4 with 2 substeps & 4 equispaced periodic Gaussians, width .40 & $Q=I_{64}/64$, $R=.025I_4$; initial RMS .60, spectral bandwidth 3; incumbent feedback coefficient .24 & .002, .006, .018 \\
P4 & Periodic Kuramoto--Sivashinsky, $L=22$, 64 points; $\Delta t=.25$, Fourier ETDRK4 with 4 substeps & 8 equispaced periodic Gaussians, width .80 & $Q=I_{64}/64$, $R=.04I_8$; initial RMS .85, spectral bandwidth 3; incumbent feedback coefficient .40 & .002, .006, .018 \\
\bottomrule
\end{tabularx}
\end{table}

\begin{figure}[h]
\centering
\includegraphics[width=\linewidth]{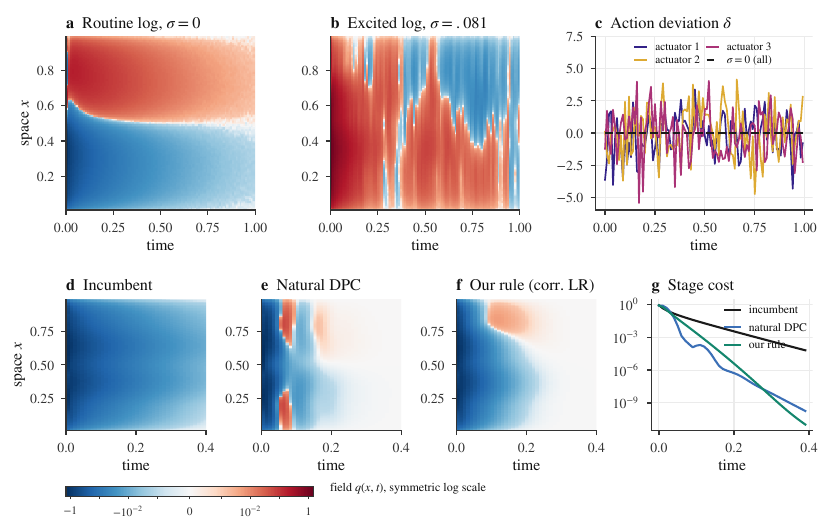}
\caption{P2 fields of two fresh-seed clusters with the same seed index. (a, b) State $q(x,t)$ along a routine log ($\sigma=0$) and an excited log ($\sigma=.081$); (c) their action deviations $\delta$ from the incumbent, zero for the routine log. (d--f) True closed loop from a common initial state under the incumbent, the natural DPC designed on a U-Net trained on the excited logs, and the corrected LR that our rule deploys; (g) their stage costs. Fields use a symmetric logarithmic scale, normalized by the largest $|q|$ in (a, b) and by the incumbent's largest $|q|$ over the first 40 steps in (d--f); the colorbar shows the former.}
\label{fig:pde}
\end{figure}

The closed-loop panels of \cref{fig:pde} use one P2 cluster at the highest excitation level, whose natural U-Net DPC is harmful and whose rule deploys a safe corrected LR; such a cluster does not exist at that level on P4.
The closed-loop panels start from the evaluation initial state whose incumbent cost is closest to the median.
On the full bank of 256 initial states the natural DPC costs 2.2\% more than the incumbent, but on this initial state it costs 4.8\% less, and the rule's controller 16.3\% less.

\subsection{Outcome Lines}
\label{app:ruler}

The same-method reference $J_{\mathrm{ref}}$ is obtained by designing the controller on the true dynamics with the same horizon, terminal cost, initial states, and guards, taking the best of at least three optimization seeds and adding seeds when their relative dispersion exceeds 0.02.
Earlier experiments called a design near-optimal when it attained 95\% of the improvement available over the incumbent, that is, when $\ell=(J-J_{\mathrm{ref}})/(J_{\mathrm{old}}-J_{\mathrm{ref}})\le0.05$.
On P2, however, the incumbent is within 18\% of the reference, so this line demanded a cost within 1\% of the reference, about seven times stricter than on P1.
We therefore measure the distance to the reference directly, $J/J_{\mathrm{ref}}-1\le0.064$, with the constant chosen so that both lines coincide on P1, where the improvement gap $(J_{\mathrm{old}}-J_{\mathrm{ref}})/J_{\mathrm{ref}}$ is 1.28.
Expressed in $\ell$, the line is loosest on P2 (\cref{tab:ruler}).
The harm line $J>1.01\,J_{\mathrm{old}}$ was likewise fixed in the preregistration, and the threshold $\kappa\ge0.31$ is an empirical value carried over from earlier experiments on P1.

\begin{table}[h]
\caption{Improvement gap of DPC over the incumbent and the line on $\ell$ equivalent to $J/J_{\mathrm{ref}}-1\le0.064$, with near-optimal counts and the balanced accuracy of $\kappa\ge0.31$ (fresh-seed cohort, excited logs) under this line and under a fixed $\ell\le0.1$.}
\label{tab:ruler}
\centering
\small
\begin{tabular}{@{}lcccccc@{}}
\toprule
& & & \multicolumn{2}{c}{Near-optimal DPC} & \multicolumn{2}{c}{Balanced accuracy of $\kappa$} \\
\cmidrule(lr){4-5}\cmidrule(l){6-7}
PDE & Gap & Equivalent line & $J/J_{\mathrm{ref}}-1\le0.064$ & $\ell\le0.1$ & $J/J_{\mathrm{ref}}-1\le0.064$ & $\ell\le0.1$ \\
\midrule
P1 & 1.28 & $\ell\le0.05$ & 54 & 69 & .808 & .783 \\
P2 & 0.18 & $\ell\le0.36$ & 64 & 32 & .720 & .672 \\
P3 & 0.66 & $\ell\le0.10$ & 63 & 66 & .869 & .856 \\
P4 & 0.62 & $\ell\le0.10$ & 45 & 45 & .944 & .944 \\
\bottomrule
\end{tabular}
\end{table}

With the fixed line $\ell\le0.1$, the interventions of \cref{sec:mechanism} are unchanged in substance: replacing only the action response makes DPC near-optimal in 54 of the 64 designs under both lines, against 1 and 4 for replacing only the on-graph prediction.
The balanced accuracy of $\kappa$ drops slightly on P1, to .783, just below the preregistered 0.8, and on P2, and is unchanged on P4.
These are descriptive analyses; the preregistered tests use $J/J_{\mathrm{ref}}-1\le0.064$.

\subsection{Surrogates}
\label{app:surrogates}

DeepONet uses branch and trunk networks with two tanh hidden layers of width 128 and 64-dimensional outputs combined by an inner product with a scalar bias.
FNO uses width 64, 16 Fourier modes, four spectral layers with pointwise convolutions, right zero-padding of 8 points, GELU activations, and a $64\to128\to1$ projection.
U-Net uses base width 32 with encoder widths 32, 64, and 128, two average-pooling and nearest-neighbor upsampling stages, residual double convolutions with kernel 3 and GELU, and zero padding on P1 and P2 and circular padding on P3 and P4.
All are trained in double precision with batch size 256 and Adam ($\beta=(0.9,0.999)$, no weight decay) from a learning rate of $10^{-3}$ halved at 50\%, 75\%, and 90\% of the epochs, for 500 epochs except DeepONet on P2 (2{,}000); states, actions, and next-state increments are scaled by their global RMS, and the loss is the mean squared error of normalized increments on 10{,}000 training and 2{,}000 validation transitions.
Five independently trained members form the ensembles used by the ensemble checks.

\subsection{Controllers, Evaluation, and Debiasing}
\label{app:controllers}

LR fits a linear model to the surrogate's predictions at 3{,}000 training states using paired perturbation queries, with an initial radius of half the action RMS, damping 0.5, and at most 20 iterations until the fit changes by at most 1\%, in reduced coordinates (the first 8 modes on P1 and P2; the mean and 8 cosine--sine pairs on P3 and P4), and solves the discrete algebraic Riccati equation; if the design fails, the incumbent is kept.
DPC optimizes a linear gain through the surrogate over 50 steps with terminal cost $5Q$ from 256 design initial states, by 1{,}000 Adam steps with learning rate .01, .003 after 500 steps, and .001 after 750; its protected endpoint keeps the best of the incumbent and the iterates.
MPC, run in the primary cohort on FNO surrogates of P2--P4, optimizes a 15-step action sequence with terminal cost $5Q$ by 64 Adam steps with step size .03 at each control step, warm-started from the shifted previous plan.
Every controller is evaluated on the true system from 256 initial states (64 for MPC) over 50 steps plus the incumbent's continuation cost, with a divergence guard over 400 steps (for MPC, over the 50 evaluation steps).
For debiasing, $\hat K$ is fitted by least squares without intercept (on the first 8 modes on P1 and P2, on the full state on P3 and P4), the ridge in \eqref{eq:debias} is $10^{-12}$ times the residual energy, the bootstrap for the abstention rule resamples 200 whole trajectories, and $\rho$ uses the 50-step rollouts and design initial states of the off-policy evaluation on the design surrogate.

\subsection{Compute}
\label{app:compute}

Production ran on two nodes with four NVIDIA A100 SXM4 80GB GPUs each.
Counting the active wall-clock time of each job times its allocated GPUs, the results reported here used about 759 GPU-hours and 1{,}143 CPU-core-hours: 24.7 for the gating stage, 2.2 for qualification, and 440.7 for the production of the primary cohort (51.2 of them for MPC), 21.0 for the exploratory analysis, and 270.4 for the fresh-seed cohort.
The repricing of \cref{app:proofs} ran on a CPU in about 11 hours.

\section{Preregistered Claims and Verdicts}
\label{app:claims}

\begin{figure}[h]
\centering
\includegraphics[width=0.55\linewidth]{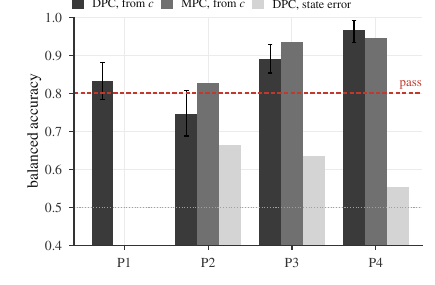}
\caption{Preregistered leave-one-cluster-out balanced accuracy (C1.1, primary cohort) of predicting near-optimal design: DPC from $c$ (dark; with the state-part error on P2--P4), MPC from $c$ on FNO (medium; likewise with the state-part error), and DPC from the state-part error alone (light), with 95\% cluster-bootstrap intervals on the DPC bars and the pass threshold in red; P1 has no MPC cell.}
\label{fig:ba}
\end{figure}

\begin{figure}[h]
\centering
\includegraphics[width=0.45\linewidth]{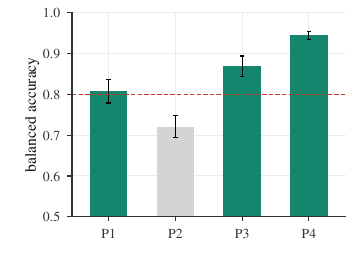}
\caption{Balanced accuracy of $\kappa\ge0.31$ for near-optimal DPC on excited logs (C2.2$'$b, fresh-seed cohort), with 95\% cluster-bootstrap intervals and the pass threshold in red; green bars passed.}
\label{fig:kappa}
\end{figure}

The preregistration documents of both cohorts are released with the code.
The primary cohort tested eight preregistered claims; its preregistered readout of the action response was a local slope near the logged states.
That readout neither beat the common checks (on P3 and P4 its stratified AUC for harmful LR was .449, against .821 for off-policy evaluation on the design surrogate) nor transferred its threshold across PDEs, because within a PDE and family it was hardly more informative than the excitation level itself (AUC .89, against .91 for the nominal $\sigma$, averaged equally over PDE--family strata).
An exploratory analysis of the primary cohort then proposed the readouts $\rho$ and $\kappa$, the abstention rule, and the deployment rule of \cref{sec:prediction,sec:mitigation}, which the fresh-seed cohort tested under revised preregistered claims.
\Cref{tab:claims} lists all claims and verdicts, including the failures; verdicts are pass, fail, or inconclusive by the preregistered criteria.
\Cref{fig:ba,fig:kappa} show the balanced accuracies behind C1.1 and C2.2$'$b.

\begin{table}[h]
\caption{Preregistered claims and verdicts. Primary cohort (C) and fresh-seed cohort (C$'$).}
\label{tab:claims}
\centering
\footnotesize
\renewcommand{\arraystretch}{1.12}
\begin{tabularx}{\linewidth}{@{}l>{\raggedright\arraybackslash}X>{\raggedright\arraybackslash}p{0.38\linewidth}@{}}
\toprule
& Claim & Verdict \\
\midrule
C1.1 & The response at the query points (with the state-part error on P2--P4) predicts near-optimal design, balanced accuracy $\ge0.8$ & DPC: pass on P1, P3, P4, fail on P2; MPC (FNO): pass on P2--P4 \\
C1.2 & Fixing only the response moves the outcome; fixing only the on-graph prediction does not & Pass on P1 (DeepONet, FNO); main line fails on P3, P4 with consistent directions; inconclusive on P2 \\
C1.3 & Excitation, coverage, and target contamination drive the response and the outcome & Excitation and coverage pass on P1, P3, inconclusive on P2, P4; contamination fails \\
C2.1 & Open-loop error is insensitive to the action response & Pass on P1; secondary line across tiers fails \\
C2.2 & The preregistered readout identifies harmful controllers better than practice checks & Fail \\
C2.3 & A threshold frozen on one PDE transfers to the others & Fail (32 of 96 clusters with harmful deployments on P3, P4) \\
C3.1 & LR deployed under the preregistered readout is safe and beats fixed policies and the best check & Fail \\
C3.2 & Short excited episodes improve DPC with their share, and a 10\% share beats doubling the logs & Share trend: pass on all four PDEs; versus doubling: fail ($p=.135$) \\
\midrule
C2.2$'$a & The gate admits fewer harmful controllers than each of ten checks at matched deployments & Pass for LR and DPC; 20 of 20 comparisons \\
C2.2$'$b & $\kappa\ge0.31$ predicts near-optimal DPC with balanced accuracy $\ge0.8$ & Pass on P1, P3, P4; fail on P2 \\
C2.3$'$ & LR under the gate is harmful in at most 5\% of excited clusters (upper bound) & Pass (1 of 240; 1.96\%) \\
C3.1$'$ & The deployment rule is safe, deploys for at least half of the excited surrogates, and beats every fixed policy & Pass \\
C3.3$'$ & Redesign on the debiased surrogate improves DPC in each PDE and family & Pass in 11 of 12 cells; fail on P2 with DeepONet \\
\bottomrule
\end{tabularx}
\end{table}

\section{Pre-Deployment Checks and Deployment Rules}
\label{app:checks}

Each check ranks the controllers by a risk direction fixed in advance; within each PDE and surrogate family, the check admits the controllers it ranks safest, as many as the gate, with ties at the boundary counted by their expected share.
\Cref{tab:checks} lists the checks and \cref{tab:rules} the deployment rules of \cref{sec:mitigation}.
The ensemble-disagreement gate uses disagreement along the rollout, the strongest practice check at detecting harmful LR, with its threshold set to deploy as often as our rule; the original-readout gate uses the primary cohort's preregistered readout.

\subsection{Robustness of the Comparisons}
\label{app:robust}

The gate's advantage over the ten checks holds when the checks may not admit surrogates on which the gate abstains: all twenty comparisons still pass.
Ranking by the nominal excitation level instead of a check would admit about 28 harmful LR and 20 harmful DPC designs at the gate's number of deployments, so the gate does more than read the excitation level.
Matched within a single excitation tier, the gate still admits fewer harmful controllers in all twenty comparisons, but the difference falls to 1.4--17\% of the harmful controllers, and both preregistered criteria hold in 7 of 10 comparisons for LR and 5 of 10 for DPC.
For the rule, the mean $\ell^\ast$ is lower than that of always deploying LR, always deploying DPC, and always keeping the incumbent by .43, .58, and .84 on the excited clusters and by .52, .64, and .70 on all clusters, and all six cluster-bootstrap intervals end at or below $-.40$.

\begin{table}[h]
\caption{The ten pre-deployment checks compared with the gate, grouped by what they measure.}
\label{tab:checks}
\centering
\small
\renewcommand{\arraystretch}{1.12}
\begin{tabularx}{\linewidth}{@{}>{\raggedright\arraybackslash}p{0.33\linewidth}>{\raggedright\arraybackslash}X>{\raggedright\arraybackslash}p{0.22\linewidth}@{}}
\toprule
Check & What it measures & Practice \\
\midrule
One-step and ten-step error & Prediction error of the surrogate on held-out logs & Model validation \\
Ensemble disagreement on the logs and along the rollout & Spread among independently trained surrogates & Model uncertainty \citep{yu2020mopo} \\
Off-policy evaluation on the design surrogate and across ensemble members & Predicted cost of the new controller relative to the incumbent & Off-policy evaluation \citep{fu2021dope} \\
Fitted Q evaluation, quadratic and neural (P2--P4) & Model-free value of the new controller from the logs & Off-policy evaluation \citep{le2019batch} \\
Action deviation & Distance of the new actions from the logged ones & Behavior regularization \citep{fujimoto2021minimalist} \\
Excitation index & Persistent excitation of the logs & System identification \citep{willems2005persistency} \\
\bottomrule
\end{tabularx}
\end{table}

\begin{table}[h]
\caption{Harm and improvement of deployment rules on the fresh-seed cohort. Harmful clusters are counted over the 240 clusters with excited logs and the 48 with routine logs; deployment share (over the 720 excited surrogates) and improvement ($1-$ mean $\ell^\ast$) are on excited logs.}
\label{tab:rules}
\centering
\small
\begin{tabular}{@{}llcccc@{}}
\toprule
& & \multicolumn{2}{c}{Harmful clusters} & & \\
\cmidrule(lr){3-4}
& Rule & excited & routine & Deployed & Improvement \\
\midrule
\multirow{3}{*}{Fixed} & Keep the incumbent & 0 & 0 & 0\% & 0\% \\
& Always natural LR & 98 & 48 & 100\% & 41\% \\
& Always natural DPC & 122 & 48 & 100\% & 26\% \\
\midrule
\multirow{3}{*}{\shortstack[l]{Screened\\natural LR}} & Ensemble-disagreement gate & 94 & 48 & 89\% & 38\% \\
& Original-readout gate & 91 & 0 & 90\% & 43\% \\
& $\rho$ gate (\cref{sec:prediction}) & 1 & 0 & 60\% & 53\% \\
\midrule
\multirow{4}{*}{Redesign} & Corrected LR, no checks & 8 & 0 & 100\% & 89\% \\
& Corrected DPC & 13 & 0 & 93\% & 85\% \\
& Smaller $\rho$ of the two & 8 & 0 & 93\% & 87\% \\
& \textbf{Our rule: corrected LR} & \textbf{1} & \textbf{0} & \textbf{89\%} & \textbf{84\%} \\
\bottomrule
\end{tabular}
\end{table}

\section{Data-Side Remedy and Ensemble Penalty}
\label{app:data}

In the primary cohort, at the highest excitation level, a share $s\in\{0,0.1,0.3,1\}$ of a fixed budget of logs was replaced by 10-step excited episodes that start from the deployment states, so that what changes with $s$ is mainly the coverage of the states controllers visit.
The preregistered trend test finds that DPC improves with $s$ on all four PDEs, with one-sided exact $p$ from $9\times10^{-12}$ to $3\times10^{-5}$, and the trend replicates with FNO; whether a 10\% share beats a control that doubles the budget of logs was not confirmed ($p=.135$).
Penalizing the DPC objective by ensemble disagreement \citep{yu2020mopo,kidambi2020morel}, with a weight of 0.01 fixed in a calibration stage, leaves the number of harmful DPC designs unchanged, 237 against 237 without the penalty.

\section{Proofs and Constructions}
\label{app:proofs}

Throughout, $\langle\cdot\rangle$ averages over a fixed bank of initial states, and for a gain $p$ we write $F_p(q)=F(q,pq)$ and $s_p(q)=q^\top Qq+(pq)^\top R(pq)$.

\subsection{One-Step Risk}
\label{app:onestep}

Suppose $\hat F(q,a)-F(q,a)=h(q)+E(q)\delta$ with $\delta=a-\Kold q$, $\mathbb E[\delta\mid q]=0$, $\Sigma(q)=\mathbb E[\delta\delta^\top\mid q]$, and finite second moments.
Expanding the square, the cross term $\mathbb E[h(q)^\top E(q)\delta\mid q]$ vanishes because $\mathbb E[\delta\mid q]=0$, and $\mathbb E[\delta^\top E^\top E\delta\mid q]=\operatorname{tr}(E\Sigma E^\top)$, which gives \eqref{eq:onestep}.
With noisy targets $q_{t+1}+\xi$, the risk gains $\mathbb E\|\xi\|^2-2\mathbb E\langle h+E\delta,\xi\rangle$.
Ten-step replay of logged actions constrains the surrogate only at the queries it visits, so two surrogates that agree there have the same ten-step error whatever their response elsewhere.

\subsection{Learning the Response}
\label{app:learner}

Residualize the logged actions $U$ and next states $Y$ on the state features with a projector $M$, and let $V=MU$, $Z=MY$, $\Gamma=V^\top V/N$, and $C=Z^\top V/N$.
Gradient flow on $\|Z-VL^\top\|_F^2/(2Na)$ from $L_0$ obeys $a\dot L=C-L\Gamma$, so along an eigenvector $v_j$ of $\Gamma$ with eigenvalue $\lambda_j$,
\[
L_tv_j=L_0v_j+\big(1-e^{-t\lambda_j/a}\big)\big(Cv_j/\lambda_j-L_0v_j\big),
\]
and directions with $\lambda_j=0$ stay at $L_0$.
Because the incumbent's actions are a function of the state, $V$ consists of the excitation alone, so $\Gamma$ vanishes as $\sigma\to0$.
How a deep network departs from this linearized flow is not determined by the logs, and the sealed prediction of $c$ per cell from this result met its criterion in 52 of 72 cells against the 54 required (\cref{tab:sealed}).

\subsection{Proof of Proposition 1}
\label{app:decomp}

Let $V^p_H=\phi$ be the common terminal cost, the true continuation cost of the incumbent, and $V^p_t(q)=s_p(q)+V^p_{t+1}(F_pq)$ the true cost-to-go of gain $p$.
At step $t$, let $X_p$ be the states reached by the surrogate under $p$, $Y_p=F_pX_p$ their true successors, $h_p=\hat F(X_p,\Kold X_p)-F(X_p,\Kold X_p)$ the on-graph error at those states, $d=\hat F(X_K,KX_K)-Y_K-h_K$ the response error along the path of $K$, and $I_p(y,e)=V^p_{t+1}(y+e)-V^p_{t+1}(y)$.
With subscript $0$ for $\Kold$ and $h_0$ transplanted by the index of the initial state, the terms of \cref{prop:decomp} are
\begin{align*}
A_t&=I_K(Y_K,d), & C_t&=I_K(Y_K,h_K+d)-I_K(Y_K,h_K)-I_K(Y_K,d),\\
B_{x,t}&=I_K(Y_K,h_K)-I_K(Y_K,h_0), & B_{w,t}&=I_K(Y_K,h_0)-I_0(Y_0,h_0),
\end{align*}
with $B_t=B_{x,t}+B_{w,t}$ collecting the change of on-graph error between the visited states and its different valuation under the two gains.
For the surrogate's error $e_p=\hat F(X_p,pX_p)-Y_p$, the Bellman recursion gives $I_p(Y_p,e_p)=V^p_{t+1}(\hat F(X_p,pX_p))-V^p_t(X_p)+s_p(X_p)$.
Summing over $t$ along the surrogate's trajectory telescopes the internal values and leaves its predicted cost minus the true cost, $\sum_tI_p(Y_p,e_p)=\hat J(p)-J(p)$.
Since $e_0=h_0$ and $e_K=h_K+d$, and the four terms sum to $I_K(Y_K,h_K+d)-I_0(Y_0,h_0)$, subtracting the two identities and averaging over the bank proves the proposition wherever all costs are finite.
No smoothness is used.
Ordering matters only through $C_t$: applied after the anchor, the response contributes $A_t+C_t$.

A design is response-dominated if $D=\sum_t\langle A_t+B_t+C_t\rangle<0$, $-A>\max(0,-B,-C)$, and $-A\ge -D/2$ for the summed terms $A,B,C$, and anchor-dominated with $A$ and $B$ exchanged.
In the primary cohort, 236 of the 237 harmful DPC designs have finite paired costs and can be priced; in the fresh-seed cohort, all 356 can.

\begin{figure}[h]
\centering
\includegraphics[width=0.45\linewidth]{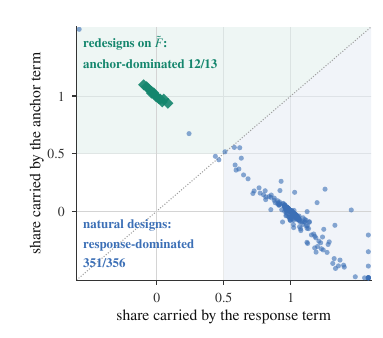}
\caption{Every harmful DPC design of the fresh-seed cohort, placed by the share of the surrogate's optimistic misestimate carried by the \textcolor{cresp}{response term} (horizontal) and the \textcolor{canch}{anchor term} (vertical); blue: natural designs on the natural surrogate; green: redesigns on the debiased surrogate; shaded: one term carries at least half of the misestimate and more than the other.}
\label{fig:theory}
\end{figure}

\textbf{Consequences for the readouts.}
Let $U_M(p)$ be the 50-step cost of $p$ on model $M$ over the design initial states, and $E_M=U_M(K)-U_M(\hat K)-[J_M(K)-J_M(\Kold)]$ the change of evaluation target.
Then $U_M(K)-U_M(\hat K)=\Delta_F+D_M+E_M$.
Off-policy evaluation on the design surrogate admits $K$ when this is negative, so it admits a harmful $K$ ($\Delta_F>0$) exactly when $D_M+E_M<-\Delta_F$, that is, when the misestimate outweighs the true cost increase.
For $\tilde F$, $U_{\tilde F}(\hat K)(\rho-1)=\Delta_F+D_{\tilde F}+E_{\tilde F}$, and if $\hat G(K-\Kold)q=F(q,Kq)-F(q,\Kold q)$ at every query along the candidate's path, then $d=0$ and $A_t=C_t=0$, leaving only the anchor terms.

\subsection{Same Response Agreement, Opposite Outcomes}
\label{app:samec}

Let $e_1,e_2,e_3$ be the standard basis, $F(q,a)=Aq+Ba$ with $A=(0,\tfrac12,2)^\top e_1^\top$ and $B=e_2$, $\Kold=-e_1^\top$, $Q=I_3$, $R=1$, and $q_0=e_1$.
Two surrogates $\hat B_\pm=\tfrac12e_2\pm e_3$, $\hat A_\pm=A-(\hat B_\pm-B)\Kold$ agree with the truth on the incumbent's graph, and for every action deviation their response agreement is $c=1/2$, with the same norm of the error orthogonal to the true response.
Designing the feedback $ke_1^\top$ by minimizing the first control cost plus the squared next state gives $k_\pm=-\hat B_\pm^\top\hat A_\pm e_1/(1+\|\hat B_\pm\|^2)\in\{-4/3,\,4/9\}$.
The true cost of $ke_1^\top$ is $J_F(k)=5+k^2+(\tfrac12+k)^2$, the incumbent's is $25/4$, and so $J_F(-4/3)=269/36$, 19.6\% above the incumbent, whereas $J_F(4/9)=1973/324$, 2.6\% below it.
The component of the error orthogonal to the true response, which $c$ ignores, decides the sign.

\subsection{Proposition 2}
\label{app:impossible}

\begin{propbox}
\begin{proposition}[No per-controller guarantee from logs]
\label{prop:impossible}
There are two smooth systems with identical logs on which the same controller is safe in one and harmful in the other, so every rule that uses only the logs admits it on both with the same probability.
\end{proposition}
\end{propbox}
\emph{Proof.}
Fix a finite noiseless log and a smooth system $F_s$ consistent with it on which the controller is safe.
Along the controller's closed-loop path, pick a reachable state--action query $z_\ast$ separated from every logged pair and every earlier query on the path, and a successor $v$ that breaches the divergence guard.
Take a smooth bump $\psi$ with $\psi(z_\ast)=1$ supported in a ball around $z_\ast$ that avoids those points, and set $F_h(z)=F_s(z)+\psi(z)\,(v-F_s(z_\ast))$.
Then $F_h$ agrees with $F_s$ on every logged transition and on the path up to $z_\ast$, but sends the closed loop to $v$, so the controller is harmful on $F_h$.
A rule that sees only the logs receives identical inputs on both systems and, with its random bits coupled, makes the same decision. \hfill$\square$

\begin{figure}[h]
\centering
\includegraphics[width=0.55\linewidth]{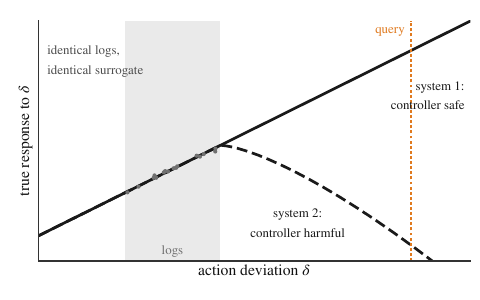}
\caption{Schematic of the construction in \cref{prop:impossible}: the true response of two systems (solid and dashed) to the action deviation $\delta$, the logged actions (gray band), and a query (orange line).}
\label{fig:impossible}
\end{figure}

The construction concerns noiseless logs and an unrestricted smooth class; a known parametric family may exclude $F_h$, which is why guarantees under further assumptions remain possible.
On the linear P1, an idealized Gaussian model of the logs yields per-controller certificates that admit 98 of 98 safe LR and 91 of 93 safe DPC designs and none of the 46 and 51 harmful ones, but its approximate form, pooled over the four PDEs, admits about 40 percentage points fewer safe controllers than the gate at the same harm (42 for LR, 40 for DPC).
\Cref{fig:impossible} sketches the construction.

\section{Sealed Predictions}
\label{app:sealed}

The predictions in \cref{tab:sealed} were derived from the primary cohort alone and committed in a hash-locked manifest before any outcome of the fresh-seed cohort was computed; the manifest is released with the code.

\begin{table}[h]
\caption{Predictions of the analysis sealed before the fresh seeds were seen, and how they fared on those seeds.}
\label{tab:sealed}
\centering
\small
\renewcommand{\arraystretch}{1.1}
\begin{tabularx}{\linewidth}{@{}>{\raggedright\arraybackslash}X>{\raggedright\arraybackslash}p{0.27\linewidth}l@{}}
\toprule
Sealed prediction & Fresh-seed result & Verdict \\
\midrule
Harmful natural DPC designs are response-dominated & 351 of 356 & Hit \\
Harmful DPC designs that off-policy evaluation admits are response-dominated, and the true response turns them into rejections & 210 of 215; 202 of 206 & Hit \\
Harmful corrected DPC designs on P2 with DeepONet are anchor-dominated & 12 of 13 & Hit \\
Balanced accuracy of $\kappa$ on each PDE, within a tolerance & 3 of 4 PDEs; P4 higher than predicted & Partial \\
Response agreement $c$ of each cell, from the learning result & 52 of 72 cells; 54 required & Miss \\
\bottomrule
\end{tabularx}
\end{table}

\end{document}